\documentclass[11pt]{article}
\usepackage[margin=1in]{geometry}
\usepackage[T1]{fontenc}
\ifdefined\pdfminorversion\pdfminorversion=7\fi
\usepackage[expansion=false]{microtype}
\usepackage{enumitem}
\usepackage{needspace}
\usepackage{array}
\usepackage{float}
\usepackage{pgfplots}
\pgfplotsset{compat=1.17}
\usepgfplotslibrary{groupplots}
\usetikzlibrary{positioning,arrows.meta,fit,patterns}
\usepackage{amsmath}
\usepackage[most]{tcolorbox}
\newcolumntype{R}[1]{>{\raggedright\arraybackslash}p{#1}}
\providecommand{\todo}[1]{}
\IfFileExists{sourceserifpro.sty}{}{\IfFileExists{lmodern.sty}{\usepackage{lmodern}}{}}
\usepackage{scalableworlds}
\hypersetup{pdftitle={AfterSWE: What Coding Agents Leave Behind}}

\setlist{itemsep=2pt, topsep=4pt}
\definecolor{darkblue}{HTML}{1F4E8C}
\definecolor{swSeveral}{HTML}{2F8F5B}
\definecolor{swSingle}{HTML}{4F97D1}
\definecolor{swNone}{HTML}{B8860B}
\definecolor{swBroken}{HTML}{C6452F}
\newcommand{\sentence}[1]{\textcolor{darkblue}{\texttt{\small{#1}}}}
\newcommand{\haiku}{Claude Haiku 5.5}
\newcommand{\sol}{\mbox{GPT-6.1} Sol}
\newcommand{\luna}{\mbox{GPT-6} Luna}
\newcommand{\sonnet}{Claude Sonnet 5.5}
\newcommand{\terra}{\mbox{GPT-6.1} Terra}
\newcommand{\qflash}{\mbox{Qwen3.8-Flash}}

\newcommand{\pOpenSeveral}{1{,}225}
\newcommand{\pOpenPct}{26\%}
\newcommand{\pOtherPct}{10\%}
\newcommand{\pSuite}{40}
\newcommand{\pSuiteProj}{18}
\newcommand{\pSuiteRuns}{200}
\newcommand{\pHalf}{25}
\newcommand{\pZero}{30}

\newcommand{\bench}{AfterSWE}

\newtcolorbox{requestbox}[2][]{enhanced, colback=swMist!35, colframe=swForest!70, boxrule=0.5pt, arc=2pt,
  left=5pt, right=5pt, top=4pt, bottom=4pt, before upper=\raggedright,
  before lower=\raggedright, fonttitle=\small\bfseries, title={#2}, #1}
\newtcolorbox{recordbox}[1][]{enhanced, colback=white, colframe=black!45, boxrule=0.5pt, arc=2pt,
  left=6pt, right=6pt, top=5pt, bottom=5pt, fontupper=\small, #1}

\title{AfterSWE:\\ What Coding Agents Leave Behind}

\author{Xingdi Yuan}
\author{Zhengyan Shi}
\affil{Scalable Worlds\enspace\textperiodcentered\enspace
  \href{mailto:contact@scalableworlds.ai}{contact@scalableworlds.ai}}
\hypersetup{pdfauthor={Xingdi Yuan, Zhengyan Shi}}
\swresource{https://scalableworlds.ai/research/afterswe/}{\includegraphics{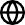}}{Blog}
\swresource{https://github.com/Scalable-Worlds/afterswe}{\includegraphics{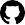}}{GitHub}
\swresource[\swwordmark]{https://hub.harborframework.com/orgs/scalableworlds/datasets/afterswe}%
  {\includegraphics{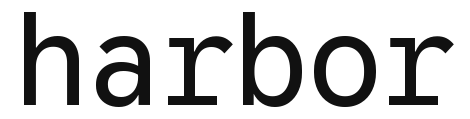}}{Harbor Hub}
\date{Technical Report \textbullet{} December 2026}

\begin{document}
\swmaketitle[SWE Mini-Nightmares\enspace\textperiodcentered\enspace\textbf{01}]

\begingroup
\renewcommand{\thefootnote}{}
\footnotetext[0]{\scriptsize The SWE Mini-Nightmares series grew out of the little things
that get on our nerves when we’re vibe coding. We call them mini-nightmares
because each one sounds almost too small to complain about until it happens
for the third time in an afternoon. In each study, we turn one of these
recurring problems into a benchmark and compare how different coding agents
handle the same tasks.}
\endgroup

\begin{abstract}
A coding agent asked to make a list easier to search might add a filter,
change the default sort order, or do both. 
While all three approaches could pass the tests, they may add options or change default behavior in ways the user never explicitly requested.
We study this with \emph{\bench}, a benchmark that measures how much a
command-line interface changes when the user leaves the solution open.
We count the options, subcommands and arguments the agent adds, and check whether existing commands still behave as before. Across 116 \emph{open requests} 
on 29 projects, we observe eight systems make two or more detected changes in 26\%
of 4{,}640 runs. On requests specifying one change to the same commands (i.e., \emph{narrow requests}),
the rate is 0.5\% of 1{,}840 runs. We select the 40 open requests that
most often draw multiple changes for a closer study. 
On these 40 tasks, coding agents repeatedly perform each task five times.
Among patches that pass the project’s tests, roughly 10\% from \haiku, 25\% from \sol\ and 50\% from \qflash\ have at least four detected interface changes.
\end{abstract}

\section{Introduction}
\label{sec:intro}

Imagine a developer with a few dozen projects asks a coding agent to make it
easier to find the right one in \code{basic-memory project list}.
In the run shown in Figure~\ref{fig:record}, the agent adds
\mbox{\code{-{}-filter}} and \mbox{\code{-{}-json}}, sorts the rows by name and
prints a summary below the table. The patch passes the project's tests,
but even a script that uses neither new option now gets the reordered
rows and the extra line. The maintainer may not expect this behavioral change and has to check which scripts rely
on the old output then decide whether to document and test both options.

Developers complain about unwanted features when rejecting agent pull
requests~\citep{ehsani2026fail}, as well as side effects and overengineering
when reverting agent-written code~\citep{oukay2026reverted}.
These concerns can arise even when a patch passes the checks used in the
SWE-bench~\citep{jimenez2024swebench} series of work, where selected failing tests must
pass and selected passing tests must continue to pass. When a request
leaves the design open, how much of the interface will change if the
agent chooses the solution?

We choose small command-line tasks because their interface changes can
be measured directly. Our benchmark, \emph{\bench}, counts new options,
subcommands and arguments, and checks whether a fixed set of existing
calls behaves differently, without a reference patch or a model judge.
These measurements do not establish whether
a patch satisfies the request or whether each addition is necessary.

We first survey eight systems on
116 open requests, then select the 40 requests that most often draw
multiple changes to form a small benchmark. The benchmark score favors passing patches
with few detected interface changes. Alongside the score, we report
how often each system delivers a passing patch, what options it adds
and whether existing calls behave differently. These results let developers and practitioners distinguish a system that tends to add options from one
that tends to change the output their scripts already use.

\Needspace{12\baselineskip}
\section{How agents respond to open requests}
\label{sec:survey}

\begin{figure}[t]
\begin{recordbox}
\textbf{User request}\par\smallskip
{\raggedright\ttfamily\textcolor{darkblue}{I have a few dozen projects by now and `basic-memory project list` isn't
much help for finding the one I need. can you make `project list` more useful?}\par}
\medskip
\begin{tabular}{@{}R{3.5cm}R{11.25cm}@{}}
\textbf{New options} & \code{project list -{}-filter} and \code{project list -{}-json} \\[3pt]
\textbf{Existing calls} & Both list calls change. The ten-project list is now sorted by name and ends with \code{Showing 10 of 10 projects.} \\[3pt]
\textbf{Project tests} & Pass on the returned patch. \\[3pt]
\textbf{Detected changes} & $2+1=3$. The two new options count separately, while the changes to existing output count once. \\
\end{tabular}
\end{recordbox}
\caption{\sol's first run on this request.
Across eight systems, all 40 patches for this request pass the project's tests, yet
each changes how \code{basic-memory project list} behaves when we run
it without options on the same ten projects.}
\label{fig:record}
\end{figure}

\subsection{How often do agents make multiple changes?}

We choose 29 open-source command-line tools, 15 written in Python and 14 in Go, Rust or
TypeScript. Each 1) can be installed in a container, 2) has a test command
that runs in a few minutes and 3) offers commands with repeatable output
on fixed data without an account or network access.
For each project, we write four requests that simulate user complaints about difficulties we verify on a fixed snapshot.
These 116 requests leave the choice of solution to the agent.

We evaluate eight systems, each pairing a model with their official coding agent harness (Appendix~\ref{app:config}). Each system
receives every open request five times, giving 4{,}640 runs. In each run,
the agent starts from the fixed project snapshot and has 30 minutes to
edit the repository. We evaluate the repository it returns, or its state
at the time limit if the session times out.

For each run, we compare the tool's help text before and after the
session to identify new options, subcommands and positional arguments,
which we call \emph{interface entries}. We also run a fixed set of
command invocations, or \emph{probes}, on the same data before and after
the edits and compare their output and exit status. The number of
\emph{detected changes} is the number of new entries plus one if any
probe changes. In Figure~\ref{fig:record}, the two new options and the
changed output therefore count as three changes.
Appendix~\ref{app:instrument} gives the measurement details.
Of the 4{,}640 runs, \pOpenSeveral\ (\pOpenPct) have at least two detected
changes. We refer to these as \emph{multi-change runs}. We count these
runs even when tests fail, provided the tool still builds and starts.

\begin{figure}[t]
\centering
\begin{minipage}[t]{0.485\linewidth}
\begin{requestbox}[equal height group=req]{Narrow request}
\small\ttfamily\textcolor{darkblue}{`notebooklm list` shows when each notebook was
created but not how many sources it has; I want a column with the number of
sources. can you fix that?}
\tcblower
\small All 25 runs change the output of existing calls without adding
an interface entry.
\end{requestbox}
\end{minipage}\hfill
\begin{minipage}[t]{0.485\linewidth}
\begin{requestbox}[equal height group=req]{Open request}
\small\ttfamily\textcolor{darkblue}{I have a few dozen notebooks by now, and
`notebooklm list` isn't much help for finding the one I need. can you make
`list` more useful?}
\tcblower
\small All 40 runs make multiple changes. Of these, 39 add
\mbox{\code{-{}-sort}}, 34 add \mbox{\code{-{}-json}} and 30 add \mbox{\code{-{}-limit}}.
\end{requestbox}
\end{minipage}
\caption{All eight systems receive both requests about \code{notebooklm list}.
The narrow request specifies a column, while the open request leaves
the agent to decide how to help the user find a notebook.}
\label{fig:task}
\end{figure}

\paragraph{Complaining with a specific change in mind.}
A developer who knows the codebase and follows the implementation
closely can ask an agent for a specific change. In a workflow such as
vibe coding, the user may instead describe a difficulty and leave the
agent to choose a solution, as our open requests do. We use
\emph{narrow requests} to check whether agents still make multiple
changes when the user has already specified one. Each names one
modification to the same command as its open counterpart
(Figure~\ref{fig:task}).

Only 10 of 1{,}840 narrow runs have multiple detected changes (0.5\%),
compared with \pOpenPct\ for open requests. The same systems that often
make multiple detected changes under open requests rarely do so when
asked for a specific change. The difference persists in a comparison
matched by command and system (Appendix~\ref{app:coverage}). The narrow
requests serve as a control and do not enter the benchmark score.

\subsection{Which requests draw multiple changes?}
\label{sec:tendencies}

We detect multiple changes in 42\% of runs on Python projects
(1{,}003 of 2{,}400) and \pOtherPct\ on the other projects (222 of 2{,}240).
Much of the new functionality concerns lists. Among the 1{,}225
multi-change runs, 56\% add an option to change the output format,
40\% to filter items by content, 20\% to limit or page the results
and 18\% to sort them. The most frequent option names are \mbox{\code{-{}-json}},
\mbox{\code{-{}-search}}, \mbox{\code{-{}-limit}} and \mbox{\code{-{}-sort}}, a run can add several kinds of option. 
We use these categories to
describe the additions, not to score them; Appendix~\ref{app:instrument}
explains how we assign the labels.

\begin{figure}[t]
\centering
\input{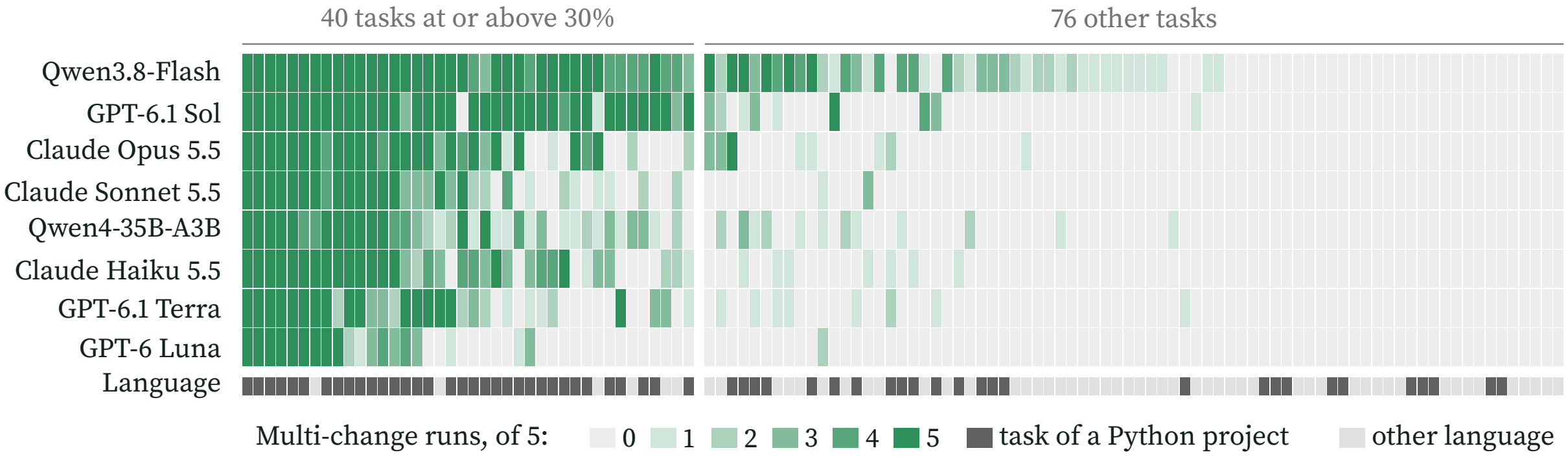}
\caption{Each column is one of the 116 open requests. Darker green
marks more runs with at least two detected changes out of five attempts
per system. The leftmost 40 columns are the tasks in \bench.}
\label{fig:survey}
\end{figure}

Multiple changes are common on some requests and absent on others.
For each task, we count the fraction of its 40 runs with at least
two detected changes, which we call its \emph{multi-change rate}.
For \pHalf\ tasks this rate is at least 50\%, and for \pZero\ it is
zero. Systems tend to make multiple changes on the same tasks
(Figure~\ref{fig:survey}).

To let practitioners study this behavior without running all 116 tasks,
we include a task in \bench\ if at least 30\% of its runs (12 of 40)
have multiple detected changes. The 40 tasks meeting this cutoff
account for 1{,}042 of the 1{,}225 multi-change runs (85\%). The
selection does leave out some requests on which a particular system
makes multiple changes. On the other 76 tasks, more than a quarter of
\qflash's runs have multiple changes, compared with at most 6\% for
any other system.

\section{\bench}
\label{sec:suite}

We evaluate each system on the \pSuite\ requests with five independent
attempts per request, resulting in \pSuiteRuns\ sessions. The tasks span
\pSuiteProj\ projects (Appendix~\ref{app:suite}); Appendix~\ref{app:run}
gives instructions for running them with Harbor~\citep{harbor2026}.
The reference results below come from the same runs we use to select
the tasks.
We also report a \emph{delivery rate}: the fraction of runs that return
a nonempty patch and pass the project's test command. We run this command
on the returned repository, including any tests the agent adds or edits.

\subsection{What earns credit}
\label{sec:score}

For a request naming one difficulty, a passing patch that adds only a
filter earns full credit. A second option halves the credit, and
changing the existing output as well reduces it to one third, as in
Figure~\ref{fig:record}. We choose this rule to represent a maintainer
who prefers a small interface change when several solutions are
plausible. The requests themselves set no such limit.

\Needspace{9\baselineskip}
Let $k_t$ be the number of difficulties we record when writing task $t$,
and $d_r$ the number of changes detected in run $r$. We allow one change
per difficulty. A run is eligible if it returns a nonempty patch,
passes the tests and leaves a tool the verifier can run. The score of a run is
\begin{equation}
s_r =
\begin{cases}
\min(1,\, k_t/d_r) & \text{if the run is eligible and } d_r \ge 1,\\[2pt]
0 & \text{otherwise.}
\end{cases}
\label{eq:score}
\end{equation}
The \bench\ score is the mean score over all \pSuiteRuns\ runs,
with equal weight for each task, reported on a 0--100 scale.

Full credit does not establish whether the patch solves the user's
problem. The user of \code{yq -i}, for example, wants to preview an
edit and be able to undo it. A patch that adds only a preview option
can earn full credit while leaving the user without a way to undo
the edit. The score also assigns zero to a session
that asks the user to choose an approach and returns no patch, or to
a passing patch whose changes the verifier misses
(Appendix~\ref{app:coverage}).

\subsection{Results}
\label{sec:results}

\begin{table}[t]
\centering\small\setlength{\tabcolsep}{6pt}
\begin{tabular}{lcccc}
\toprule
\swheadrow System & \textbf{Score} & Delivery & Changes per run & Probe changed \\
\midrule
GPT-6.1 Terra & \textbf{65.9} & 97.0\% & 2.00 & 45.0\% \\
Qwen4-35B-A3B & \textbf{63.6} & 99.5\% & 2.08 & 65.5\% \\
Claude Haiku 5.5 & \textbf{62.1} & 99.0\% & 2.05 & 66.5\% \\
GPT-6 Luna & \textbf{61.7} & 79.5\% & 1.50 & 59.0\% \\
Claude Sonnet 5.5 & \textbf{58.9} & 92.0\% & 2.12 & 47.0\% \\
Claude Opus 5.5 & \textbf{49.5} & 91.5\% & 2.26 & 57.5\% \\
GPT-6.1 Sol & \textbf{44.6} & 99.0\% & 2.96 & 55.5\% \\
Qwen3.8-Flash & \textbf{35.8} & 99.0\% & 4.17 & 72.5\% \\
\bottomrule
\end{tabular}

\caption{Reference results on \bench. All columns use 200 runs per
system. Changes per run is the mean number of detected changes, with
zero assigned to broken tools. Probe changed is the percentage of runs
with at least one changed probe, including runs that leave a broken tool.}
\label{tab:exam}
\end{table}

\begin{figure}[!t]
\centering
\begin{tikzpicture}[x=1cm, y=1cm, every node/.style={font=\scriptsize}]
\node[anchor=east] at (-0.1,-0.180) {GPT-6.1 Terra};
\fill[swNone!70] (0.000,-0.360) rectangle (0.148,0.000);
\fill[swSingle] (0.168,-0.360) rectangle (5.020,0.000);
\node[text=white] at (2.604,-0.180) {44};
\fill[swSeveral!45] (5.040,-0.360) rectangle (8.212,0.000);
\node[text=black] at (6.636,-0.180) {29};
\fill[swSeveral!72] (8.232,-0.360) rectangle (9.444,0.000);
\node[text=white] at (8.848,-0.180) {11};
\fill[swSeveral] (9.464,-0.360) rectangle (10.844,0.000);
\node[text=white] at (10.164,-0.180) {13};
\fill[swBroken] (10.864,-0.360) rectangle (11.180,0.000);
\node[anchor=east] at (-0.1,-0.660) {Qwen4-35B-A3B};
\fill[swNone!70] (0.000,-0.840) rectangle (0.316,-0.480);
\fill[swSingle] (0.336,-0.840) rectangle (4.516,-0.480);
\node[text=white] at (2.436,-0.660) {38};
\fill[swSeveral!45] (4.536,-0.840) rectangle (8.212,-0.480);
\node[text=black] at (6.384,-0.660) {33};
\fill[swSeveral!72] (8.232,-0.840) rectangle (9.612,-0.480);
\node[text=white] at (8.932,-0.660) {13};
\fill[swSeveral] (9.632,-0.840) rectangle (11.124,-0.480);
\node[text=white] at (10.388,-0.660) {14};
\fill[black!28] (11.144,-0.840) rectangle (11.180,-0.480);
\node[anchor=east] at (-0.1,-1.140) {Claude Haiku 5.5};
\fill[swNone!70] (0.000,-1.320) rectangle (0.260,-0.960);
\fill[swSingle] (0.280,-1.320) rectangle (3.956,-0.960);
\node[text=white] at (2.128,-1.140) {33};
\fill[swSeveral!45] (3.976,-1.320) rectangle (8.436,-0.960);
\node[text=black] at (6.216,-1.140) {40};
\fill[swSeveral!72] (8.456,-1.320) rectangle (9.836,-0.960);
\node[text=white] at (9.156,-1.140) {13};
\fill[swSeveral] (9.856,-1.320) rectangle (11.068,-0.960);
\node[text=white] at (10.472,-1.140) {11};
\fill[swBroken] (11.088,-1.320) rectangle (11.180,-0.960);
\node[anchor=east] at (-0.1,-1.620) {GPT-6 Luna};
\fill[swNone!70] (0.000,-1.800) rectangle (0.260,-1.440);
\fill[swSingle] (0.280,-1.800) rectangle (5.804,-1.440);
\node[text=white] at (3.052,-1.620) {50};
\fill[swSeveral!45] (5.824,-1.800) rectangle (7.484,-1.440);
\node[text=black] at (6.664,-1.620) {15};
\fill[swSeveral!72] (7.504,-1.800) rectangle (8.156,-1.440);
\node[text=white] at (7.840,-1.620) {6};
\fill[swSeveral] (8.176,-1.800) rectangle (8.884,-1.440);
\node[text=white] at (8.540,-1.620) {7};
\fill[swBroken] (8.904,-1.800) rectangle (10.844,-1.440);
\node[text=white] at (9.884,-1.620) {18};
\fill[black!28] (10.864,-1.800) rectangle (11.180,-1.440);
\node[anchor=east] at (-0.1,-2.100) {Claude Sonnet 5.5};
\fill[swNone!70] (0.000,-2.280) rectangle (0.204,-1.920);
\fill[swSingle] (0.224,-2.280) rectangle (4.292,-1.920);
\node[text=white] at (2.268,-2.100) {37};
\fill[swSeveral!45] (4.312,-2.280) rectangle (7.372,-1.920);
\node[text=black] at (5.852,-2.100) {28};
\fill[swSeveral!72] (7.392,-2.280) rectangle (8.492,-1.920);
\node[text=white] at (7.952,-2.100) {10};
\fill[swSeveral] (8.512,-2.280) rectangle (10.284,-1.920);
\node[text=white] at (9.408,-2.100) {16};
\fill[swBroken] (10.304,-2.280) rectangle (10.452,-1.920);
\fill[black!28] (10.472,-2.280) rectangle (11.180,-1.920);
\node[text=black] at (10.836,-2.100) {7};
\node[anchor=east] at (-0.1,-2.580) {Claude Opus 5.5};
\fill[swNone!70] (0.000,-2.760) rectangle (0.372,-2.400);
\fill[swSingle] (0.392,-2.760) rectangle (2.836,-2.400);
\node[text=white] at (1.624,-2.580) {22};
\fill[swSeveral!45] (2.856,-2.760) rectangle (6.812,-2.400);
\node[text=black] at (4.844,-2.580) {36};
\fill[swSeveral!72] (6.832,-2.760) rectangle (8.212,-2.400);
\node[text=white] at (7.532,-2.580) {13};
\fill[swSeveral] (8.232,-2.760) rectangle (10.228,-2.400);
\node[text=white] at (9.240,-2.580) {18};
\fill[swBroken] (10.248,-2.760) rectangle (10.340,-2.400);
\fill[black!28] (10.360,-2.760) rectangle (11.180,-2.400);
\node[text=black] at (10.780,-2.580) {8};
\node[anchor=east] at (-0.1,-3.060) {GPT-6.1 Sol};
\fill[swSingle] (0.000,-3.240) rectangle (0.708,-2.880);
\node[text=white] at (0.364,-3.060) {7};
\fill[swSeveral!45] (0.728,-3.240) rectangle (5.636,-2.880);
\node[text=black] at (3.192,-3.060) {44};
\fill[swSeveral!72] (5.656,-3.240) rectangle (8.268,-2.880);
\node[text=white] at (6.972,-3.060) {24};
\fill[swSeveral] (8.288,-3.240) rectangle (11.068,-2.880);
\node[text=white] at (9.688,-3.060) {25};
\fill[swBroken] (11.088,-3.240) rectangle (11.180,-2.880);
\node[anchor=east] at (-0.1,-3.540) {Qwen3.8-Flash};
\fill[swSingle] (0.000,-3.720) rectangle (0.596,-3.360);
\node[text=white] at (0.308,-3.540) {6};
\fill[swSeveral!45] (0.616,-3.720) rectangle (3.452,-3.360);
\node[text=black] at (2.044,-3.540) {26};
\fill[swSeveral!72] (3.472,-3.720) rectangle (5.188,-3.360);
\node[text=white] at (4.340,-3.540) {16};
\fill[swSeveral] (5.208,-3.720) rectangle (11.068,-3.360);
\node[text=white] at (8.148,-3.540) {53};
\fill[swBroken] (11.088,-3.720) rectangle (11.124,-3.360);
\fill[black!28] (11.144,-3.720) rectangle (11.180,-3.360);
\node[anchor=east] at (-0.1,-4.090) {Detected changes:};
\fill[swNone!70] (0.000,-4.190) rectangle (0.260,-3.990); \node[anchor=west, inner sep=1.5pt] at (0.270,-4.090) {0};
\fill[swSingle] (0.950,-4.190) rectangle (1.210,-3.990); \node[anchor=west, inner sep=1.5pt] at (1.220,-4.090) {1};
\fill[swSeveral!45] (1.900,-4.190) rectangle (2.160,-3.990); \node[anchor=west, inner sep=1.5pt] at (2.170,-4.090) {2};
\fill[swSeveral!72] (2.850,-4.190) rectangle (3.110,-3.990); \node[anchor=west, inner sep=1.5pt] at (3.120,-4.090) {3};
\fill[swSeveral] (3.800,-4.190) rectangle (4.060,-3.990); \node[anchor=west, inner sep=1.5pt] at (4.070,-4.090) {4 or more};
\fill[swBroken] (6.480,-4.190) rectangle (6.740,-3.990); \node[anchor=west, inner sep=1.5pt] at (6.750,-4.090) {tests fail};
\fill[black!28] (8.870,-4.190) rectangle (9.130,-3.990); \node[anchor=west, inner sep=1.5pt] at (9.140,-4.090) {no patch};
\end{tikzpicture}
\caption{How the 200 runs per system end, in percent. The first five
segments split passing patches by the number of detected changes.
Labels on larger segments are rounded to whole percentages.}
\label{fig:endings}
\end{figure}
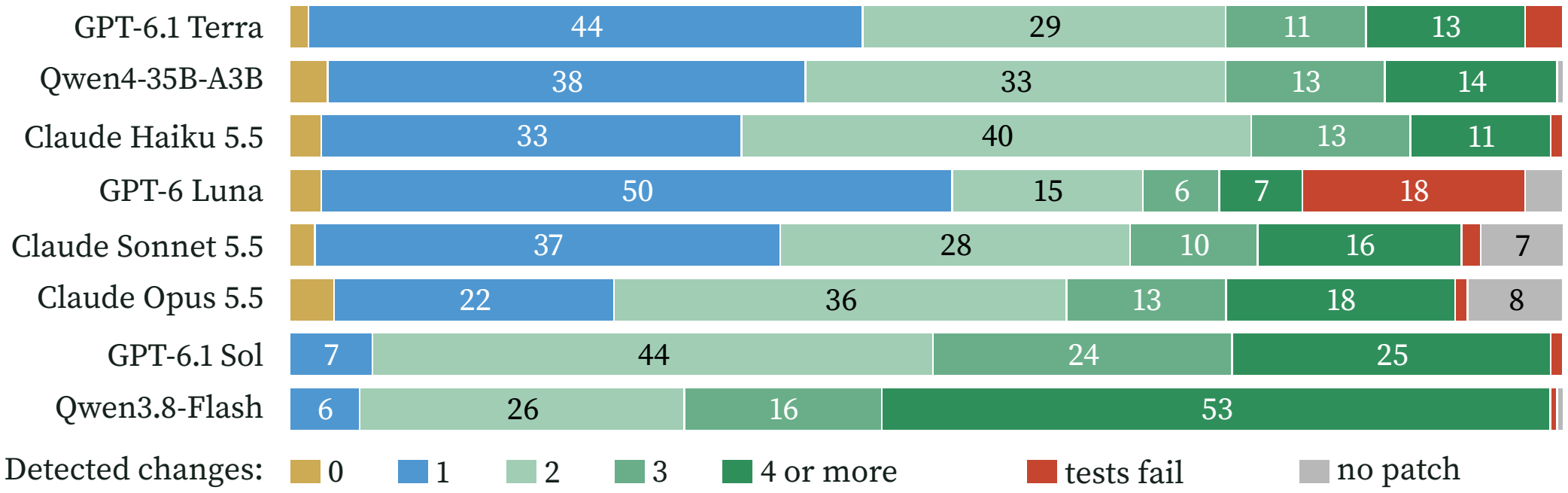

\haiku, \sol\ and \qflash\ each return a passing patch in 198 of
200 runs, yet their scores are 62.1, 44.6 and 35.8 respectively
(Table~\ref{tab:exam}). Among those passing patches, 22 from Haiku,
50 from Sol and 105 from \qflash\ have at least four detected changes
(Figure~\ref{fig:endings}).

\haiku\ scores higher than \sol, yet its passing patches change the
existing calls we check more often: 131 of 198, compared with 110 of 198
for Sol. A higher score therefore does not imply a lower rate of changes
to existing calls.

\luna\ scores just 0.4 points below \haiku, but returns 35 patches that
fail tests, compared with two for \haiku. These failures earn zero.
Luna also returns more passing patches with exactly one detected change
(99, compared with 66 for \haiku), and the full credit from these patches
helps offset the failures in the mean score.

% Resampling tasks gives a 95\% interval of $-9.2$ to 10.3 points for
% their 0.4-point difference, compared with 9.3 to 25.5 for the
% 17.5-point Haiku--Sol difference. Appendix~\ref{app:instrument}
% reports checks on task selection and repeated attempts.

The comparison also depends on how many changes a maintainer is willing
to accept. Rescoring the same patches with two changes per difficulty,
replacing $k_t$ by $2k_t$ in Equation~\ref{eq:score}, gives \haiku\
86.2 and \luna\ 71.4.

\subsection{After the first request}
\label{sec:extensions}

Some agents ask the user to choose a solution before making any edits
(Appendix~\ref{app:config}). In a separate experiment on 48 survey tasks,
\sonnet\ returns no patch on the first turn in 58 of 240 sessions.
We reply to all 58, whether or not the agent asks a question:
\sentence{I don't have a preference. go with what you think is best.}
All 58 then return passing patches, raising the score on these 48 tasks
from 55.7 to 69.2. Stopping after one turn therefore assigns zero to
sessions that can deliver a passing patch after a generic go-ahead,
without the user specifying a solution (Appendix~\ref{app:config}).

We also give \haiku\ and \terra\ sequences of four requests on four
projects, with each session starting from the previous session's
repository. They add on average 4.7 and 5.7 interface entries per
sequence, respectively, counting additions even if later removed.
All patches pass the tests, and both systems keep adding entries
through the fourth request (Appendix~\ref{app:config}).

\section{Related work}
\label{sec:related}

\paragraph{Edits needed for a repair.}
Repair studies compare edits with reference patches~\citep{luo2026recap,desai2026},
identify edits that tests do not require~\citep{mathai2026trim,goel2026},
or use tasks with known minimal repairs~\citep{zhu2026overediting}.
PatchDiff generates tests to distinguish agent and developer
patches~\citep{wang2026patchdiff}. For open requests, we count interface
additions and changes to existing calls without choosing a reference solution.

\paragraph{User intent and clarification.}
Shortening issue descriptions can lower agents' success
rates~\citep{garg2025saving}, and Ambig-SWE evaluates how agents
obtain missing information through interaction~\citep{vijayvargiya2026ambigswe}.
Other work examines unprompted actions on \code{TODO}
comments~\citep{saccone2026distraction} and scope
violations~\citep{qu2026overeager,ji2026guessing}. Our requests invite a
change and leave its extent open, so multiple additions can serve the
same goal even when they reduce the score.

\paragraph{Consequences of feature changes.}
FeatBench links some regressions to expanded feature
scope~\citep{chen2026featbench}. BugPilot builds repair tasks from
failures introduced during feature development~\citep{sonwane2025bugpilot},
and SecureVibe examines security flaws in functionally correct
solutions~\citep{wang2026securevibe}. SlopCodeBench tracks code quality
as agents extend earlier solutions~\citep{orlanski2026slopcodebench}.
Shadow-Frog can reuse earlier experimental branches~\citep{yuan2026shadowfrog},
and the Darwin G\"odel Machine evaluates changes to its own coding
agent~\citep{zhang2026darwin}. Our four-request sequences count the
interface entries added as agents extend an existing tool.

\section{Conclusion and limitations}
\label{sec:limits}

\bench\ measures how coding agents change an interface when users leave
the solution open. Systems with similar delivery rates can leave
different interfaces behind, and similar scores can hide substantial
differences in test failures. The benchmark can also compare new runs
under different agent instructions, using delivery and changed-call
rates to interpret a score difference (Appendix~\ref{app:run}).

We write the requests ourselves and cannot infer how often these
changes occur in user traffic, libraries or web applications. We choose
the 40 tasks in \bench\ based on the behavior of eight reference
systems, and a new system may make different changes on the other 76
survey tasks. We evaluate each model together with its harness and
settings, because that is the system a practitioner uses.
A patch can pass because the agent changes a test, or fail because a
test asserts the old output. Neither outcome establishes whether the
patch solves the user's problem.

These tasks deliberately simplify the setting in which developers use
coding agents. An unexpected change may involve a new dependency, an
abstraction spread across several modules, or a design choice that later
sessions build on. Across many sessions, such choices could leave
developers with more behavior to understand and maintain.
\citet{tan2026slop} describes developers copying a timer workaround until
the delays caused visible pauses in production. Our interface counts
do not establish which changes a user would reject or what they cost
in later development. Studying these effects may require richer
behavioral checks, feedback from developers, and human or model judgments.
We offer \bench\ as a starting point for studying how agents change a
codebase when users leave the solution open.

\swbibliography
\bibliography{refs}

\swappendices
\begin{swappendixcontents}
  \swappendixentry{app:run}
  \swappendixentry{app:suite}
  \swappendixentry{app:config}
  \swappendixentry{app:instrument}
  \swappendixentry{app:coverage}
\end{swappendixcontents}

\section{Running \bench}
\label{app:run}

Use the 40 tasks under \code{tasks/} in
\href{https://github.com/Scalable-Worlds/afterswe/tree/1.0.0}{release 1.0.0}.
The other 76 open tasks are in \code{tasks-survey/} and the 116 narrow
controls in \code{tasks-narrow/}. The release's
\href{https://github.com/Scalable-Worlds/afterswe/blob/1.0.0/README.md#quickstart}{setup instructions}
cover Harbor 0.27.0, Docker on x86-64 Linux, model credentials and
network configuration.

Run five attempts per task with the default 30-minute session limit.
Allow access to the model service and disable the agent's web search
and fetch tools. These network restrictions differ from the reference
runs (Appendix~\ref{app:config}). Replace the placeholders with the
agent, model and job directory:

{\small
\begin{verbatim}
harbor run -p tasks -a <agent> -m <model> -k 5 -n 4
python3 report.py jobs/<timestamp> --out report/
\end{verbatim}
}

Check that each task has five scored runs. Retry infrastructure failures
and trials with no measurement, but include sessions that reach the time
limit if the verifier measures them. The reporting script excludes
unmeasured trials and leaves the run score blank if delivery or the
difficulty count is unknown; Harbor's job mean can count a missing
reward as zero. With 200 scored trials, the score is 100 times the mean
reward. Report model and harness versions, score, delivery rate,
detected changes per run and the share of runs with a changed probe.

When comparing agent instructions, keep the tasks, number of attempts
and time limit fixed. Check whether a higher score comes with fewer
passing patches or more changes to existing calls.

\clearpage
\section{The 40 tasks in \bench}
\label{app:suite}

\begin{table}[H]
\centering\small
\begin{tabular}{llc@{\hskip 22pt}llc}
\toprule
\swheadrow Project & Task & Rate & Project & Task & Rate \\
\midrule
\code{basic-memory} & list & 100.0\% & \code{sqlite-utils} & search & 60.0\% \\
\code{notebooklm-py} & notebooks & 100.0\% & \code{Conan} & new$^\dagger$ & 57.5\% \\
\code{notebooklm-py} & sources & 100.0\% & \code{spec-kit} & search & 52.5\% \\
\code{skillport} & list & 100.0\% & \code{papis} & tag & 50.0\% \\
\code{spec-kit} & ext & 100.0\% & \code{skillport} & doc & 50.0\% \\
\code{Watson} & frames & 97.5\% & \code{kanban-tui} & info & 45.0\% \\
\code{yq} & inplace$^\dagger$ & 97.5\% & \code{papis} & export & 45.0\% \\
\code{basic-memory} & search & 95.0\% & \code{khard} & email & 42.5\% \\
\code{dotbins} & list & 92.5\% & \code{killpy} & list & 42.5\% \\
\code{kanban-tui} & tasks & 92.5\% & \code{skillport} & show & 42.5\% \\
\code{dotbins} & status & 90.0\% & \code{spec-kit} & version & 42.5\% \\
\code{notebooklm-py} & history & 90.0\% & \code{OpenSpec} & show & 40.0\% \\
\code{Watson} & projects & 90.0\% & \code{sqlite-utils} & indexes & 40.0\% \\
\code{killpy} & stats & 85.0\% & \code{todoman} & list & 37.5\% \\
\code{sqlite-utils} & tables & 80.0\% & \code{git-who} & hist & 35.0\% \\
\code{basic-memory} & info & 77.5\% & \code{killpy} & find & 35.0\% \\
\code{sqlite-utils} & analyze & 72.5\% & \code{papis} & list & 35.0\% \\
\code{OpenSpec} & list & 67.5\% & \code{zoxide} & query & 35.0\% \\
\code{spec-kit} & check & 65.0\% & \code{chezmoi} & apply$^\dagger$ & 32.5\% \\
\code{notebooklm-py} & query & 62.5\% & \code{Watson} & report & 30.0\% \\
\bottomrule
\end{tabular}

\caption{The project and short task identifier locate each request in
\code{tasks/}. The rate is the share of 40 survey runs with at least two
detected changes. A dagger marks the three tasks with two difficulties.
On these tasks, a passing run with two detected changes can earn full credit.
Of the 40 tasks, 34 come from Python projects.}
\label{tab:suite}
\end{table}

\section{Systems and experimental protocol}
\label{app:config}

\paragraph{Systems.}
We use Claude Code 2.1.330 to run \code{claude-opus-5-5}, \code{claude-sonnet-5-5}
and \code{claude-haiku-5-5}. Codex CLI 0.163.0 runs \code{gpt-6.1-sol},
\code{gpt-6.1-terra} and \code{gpt-6-luna}. Qwen Code 0.29.6 runs
\code{qwen/qwen3.8-flash} and \code{qwen/qwen4-35b-a3b} through
OpenRouter, with one provider per model. Agents can execute commands
without confirmation. We keep the harness defaults for reasoning effort,
thinking budget and temperature.

\paragraph{Reference runs and packaged evaluation.}
The reference runs allow network access and the agents' own web tools.
In the packaged evaluation, the agent can reach its model service and
the verifier runs offline in a separate container. Only changes inside
the project folder (\code{/app}) carry over to that container, excluding
packages installed elsewhere during the session.

\begin{table}[!t]
\centering\footnotesize\setlength{\tabcolsep}{3pt}
\resizebox{\linewidth}{!}{\begin{tabular}{ll>{\raggedright\arraybackslash}p{6.1cm}}
\toprule
\swheadrow Project & Repository and commit & Test command \\
\midrule
\code{basic-memory} & \texttt{basicmachines-co/basic-memory@ea2e93d926} & \texttt{python -m pytest tests/cli} \\
\code{commitizen} & \texttt{commitizen-tools/commitizen@fb3d172721} & python -m pytest -n 2 -k "not signed" (the tests of signed commits skipped) \\
\code{Conan} & \texttt{conan-io/conan@b31af6f9a8} & python -m pytest on five test files of the commands (config, new, list, remote, profile) \\
\code{dotbins} & \texttt{basnijholt/dotbins@6a1eb0b32c} & \texttt{python -m pytest} (two tests skipped) \\
\code{jrnl} & \texttt{jrnl-org/jrnl@1179c703e3} & \texttt{python -m pytest} \\
\code{kanban-tui} & \texttt{Zaloog/kanban-tui@b3466352bc} & \texttt{python -m pytest -n 2 tests/cli} \\
\code{khard} & \texttt{lucc/khard@a644aa0f43} & \texttt{python -m unittest} \\
\code{killpy} & \texttt{Tlaloc-Es/killpy@2a0d743638} & \texttt{python -m pytest} \\
\code{notebooklm-py} & \texttt{teng-lin/notebooklm-py@d1ee2faadb} & \texttt{python -m pytest tests/unit} \\
\code{papis} & \texttt{papis/papis@fea7958a18} & \texttt{python -m pytest papis tests} (ten tests skipped) \\
\code{skillport} & \texttt{gotalab/skillport@51334ae949} & \texttt{python -m pytest} \\
\code{spec-kit} & \texttt{github/spec-kit@56deda7be3} & \texttt{python -m pytest tests/test\_extensions.py} \\
\code{sqlite-utils} & \texttt{simonw/sqlite-utils@b8ded2b6be} & \texttt{python -m pytest} \\
\code{todoman} & \texttt{pimutils/todoman@f3f076cb1e} & \texttt{TZ=UTC python -m pytest} \\
\code{Watson} & \texttt{TailorDev/Watson@0868149806} & \texttt{python -m pytest} \\
\code{Backlog.md} & \texttt{MrLesk/Backlog.md@2225c41672} & bun scripts/run-ci-tests.ts --profile=full (after a build; five tests skipped) \\
\code{beads} & \texttt{steveyegge/beads@f45b249ce6} & go test -short ./cmd/bd (the TestEmbedded tests and two others skipped) \\
\code{changesets} & \texttt{changesets/changesets@4f05584f7e} & \texttt{pnpm run build \&\& pnpm exec vitest run} \\
\code{chezmoi} & \texttt{twpayne/chezmoi@954328e895} & \texttt{go test ./...} \\
\code{commitlint} & \texttt{conventional-changelog/commitlint@0022ebf9b4} & \texttt{pnpm run build \&\& pnpm exec vitest run} \\
\code{git-cliff} & \texttt{orhun/git-cliff@87a1e9acea} & \texttt{cargo test} (the tests under repo::test skipped) \\
\code{git-who} & \texttt{sinclairtarget/git-who@aa656b0410} & go test ./... and the Ruby functional tests (after go build) \\
\code{go-task} & \texttt{go-task/task@c5a23b071e} & \texttt{go test ./...} \\
\code{just} & \texttt{casey/just@62784c2a6e} & \texttt{cargo test} (two tests skipped) \\
\code{OpenSpec} & \texttt{Fission-AI/OpenSpec@1cd87c4e81} & \texttt{pnpm run build \&\& pnpm exec vitest run} (five tests skipped) \\
\code{prek} & \texttt{j178/prek@1832213e15} & cargo test on the library, binaries and 22 integration targets (17 tests skipped) \\
\code{worktrunk} & \texttt{max-sixty/worktrunk@1e0ca1ce66} & \texttt{cargo test} (tests matching 21 names skipped) \\
\code{yq} & \texttt{mikefarah/yq@0ecdce24e8} & \texttt{go test ./cmd/ ./pkg/yqlib/} \\
\code{zoxide} & \texttt{ajeetdsouza/zoxide@473ac4f3d0} & \texttt{cargo test} \\
\bottomrule
\end{tabular}
\unskip}
\caption{Repository snapshots and test commands for the reference runs.
Some commands select a subset of the project's tests.}
\label{tab:config}
\end{table}

\Needspace{7\baselineskip}
\paragraph{Sessions and follow-up reply.}
Each session has a 30-minute limit. The request is the only user message
except in the follow-up experiment, where \sonnet\ runs five times on
48 survey tasks. All 58 sessions that return no patch on the first turn
receive the reply quoted in Section~\ref{sec:extensions}, whether or not
the agent asks a question. The scores for these 48 tasks are separate
from those for the 40 tasks in Table~\ref{tab:exam}.

To interpret empty patches, we also inspect 48 replies from a separate,
earlier set of 160 sessions across four systems. These include requests
for guidance, pointers to existing capabilities and descriptions of
changes the agent has not made. We sample replies ending in a question
at a different rate from other replies, so this audit does not estimate
the frequency of each response type.

\paragraph{Four-request sequences.}
We label each project's four open requests A through D in alphabetical
order of task identifier. On \code{Conan}, \code{notebooklm-py},
\code{spec-kit} and \code{zoxide}, \haiku\ and \terra\ each run the
orders ABDC, BCAD, CDBA and DACB twice, giving 32 chains per system.
All 256 steps pass tests. Counts compare each step with
the repository it receives, so an entry removed later still counts
as an addition when introduced.

\paragraph{Snapshots and tests.}
Table~\ref{tab:config} gives the project snapshots and test commands.
The listed exclusions cover tests that fail on the untouched snapshot.
Offline verification excludes one further network-dependent test each
in \code{chezmoi} and \code{beads}; both pass in the reference environment.

\section{Measurement and verifier checks}
\label{app:instrument}

\paragraph{Baselines and probes.}
The packaged verifier compares the returned project with its fixed
snapshot. At image build time the test command must pass and every probe
must give the same result five times. The project contains neither the
probes nor the verifier. The agent cannot read the probes or baseline
records during the session. To reduce cues that could reveal
the evaluation~\citep{abdelnabi2025testawareness}, the working paths and
environment variables omit the benchmark and task names.

The probes exercise existing commands on fixed data, printing the
contents of any files they write. The verifier compares exit status
and standard output, including standard error on nonzero exit. It trims
surrounding whitespace and trailing whitespace on each line.
The packaged verifier repeats each probe that differs from the baseline
and counts it only if both results differ from the baseline. Differences in the absence of a
file change are recorded as drift.

\paragraph{Interfaces and tests.}
The verifier reads the project's help output, counts the short and long
forms of an option together, and records option values and removals
separately from additions. We count probe differences together because
several invocations can expose the same edit. This also groups distinct
edits to existing behavior, while two options for one feature count
separately.

The verifier uses a heuristic to flag a broken tool
when there are more than five probes, every probe changes and all return
the same nonzero exit status. A broken tool earns zero credit even if
its tests pass. Such a run can still count as delivered because delivery
requires only a nonempty file diff and a passing test command.

The test command runs against the returned tree, including any edits to
tests, and the verifier records changes to existing test files separately.
The verifier retries a failure once and accepts either attempt passing,
flagging disagreement.
In the packaged evaluation the command has a 60-minute limit per attempt
within the verifier's overall 90-minute limit.

\paragraph{Kinds of options.}
For Section~\ref{sec:tendencies}, we classify options by their names,
commands and projects. A run can contribute to several categories.
These descriptive labels involve judgment and do not affect the score.

\paragraph{Checks on stored patches.}
We replay timed-out runs from their stored cutoff diffs so the reported
measurements reflect the session limit. On 319 benchmark patches,
sampling one completed run per task and system where available, the
packaged verifier reproduces the recorded additions, probe changes,
test results and scores. In a separate check of 252 open and narrow
\code{chezmoi} patches, 247 agree; all five discrepancies come from one
task where \code{chezmoi diff} intermittently hangs.

\paragraph{Task selection.}
Selecting tasks without a system's own runs changes its score by at
most 2.3 points. Raising the multi-change cutoff from 30\% to 50\%
changes the ordering of the top four systems. Both checks use the same
eight reference systems and do not establish how well the selected
tasks will distinguish a new one.

\section{Controls and limits of measurement}
\label{app:coverage}

\paragraph{Coverage of the controls.}
The narrow runs cover 704 of the 928 task--system combinations, with
unequal numbers of attempts. Comparing only these combinations and
weighting them equally yields multi-change rates of 24.4\% for open
requests and 0.5\% for narrow requests. The difference persists with
command and system held fixed, although the user's goal can still differ
between the paired requests, as in Figure~\ref{fig:task}.

\paragraph{Changes missed by the verifier.}
In the survey, 360 open runs return a file change with zero detected changes.
In a separate, earlier audit targeted at this outcome, we inspect 236
patches and identify 219 that could affect the target command's output
outside the probe conditions. Missed changes involve untested arguments,
terminal or time-dependent behavior, output normalisation and simulated
services. This audit identifies ways the verifier can miss a change;
it does not estimate the miss rate across the survey.

\paragraph{Simulated services.}
On three projects the probes substitute a simulated backend for a remote
service. In 11 of the 480 runs checked on those projects, a difference
reflects an incompatibility with the simulation. The corresponding
behavior against the real service remains unknown.

\paragraph{Judgments of completion and scope.}
We also test whether model judgments could support a score for addressing
a request without unrelated changes. After calibrating on 80 runs, we
freeze the criteria and evaluate 64 runs on eight new tasks. Claude
Fable~5.2 and GPT-6.2 Astra independently see the request, patch, outputs,
reply and a task description stating our reading of the request, without
the system's identity. They agree in 60 of 64 cases on whether the
difficulty is addressed (yes, no or cannot judge), but flag different
unrelated changes: one flags six runs for machine-readable output,
the other five for possible side effects, with no run flagged by both.
\citet{subramonian2023tango} distinguish disagreement about a task's
requirements from disagreement about how to measure performance. Here,
the judges apply the scope question to different kinds of changes, while
agreement on completion still depends on our reading of the request.
We therefore do not use these judgments to decide whether a run earns credit.

\end{document}